# ENHANCING WASTE MANAGEMENT-A YOLOV8 BASED DEEP LEARNING APPROACH FOR CLASSIFICATION AND COMPARATIVE ANALYSIS WITH CNNS

UMLA Nawarathne
*Department of Computer Science and Engineering, University of Moratuwa, Sri Lanka*

Malithi Nawarathne
*Faculty of Computing, Sri Lanka Institute of Information Technology, Sri Lanka*

## ABSTRACT

*To address the rising issue of global waste accumulation, effective and precise waste classification systems are required, which would be helpful for recycling and sustainable waste management activities. Traditional manual waste sorting is usually labor intensive, time consuming, and prone to human error, indicating a significant need for automated methods. This study provides an attempt toward addressing this issue through testing deep learning models for automated and efficient waste classification using the ‘Waste Recycling Plant’ dataset, which is available from Kaggle. This study conducts a performance comparison of YOLO (You Only Look Once) models with some of the most well-known Convolutional Neural Network (CNN) architectures, such as DenseNet201, ResNet101V2, InceptionResNetV2, and NASNetLarge. Even though ResNet101V2 has achieved an impressive accuracy of 87%, after a through extensive experiments, YOLOv8’s model significantly improved the object classification, achieving 90% classification performance overall, and was the best performing model evaluated relative to the same task. The contributions of this work indicate that YOLOv8’s improved architecture and processing efficiency are ideal for deployment in automated waste sorting facilities. Overall, this study contributes to the growing development of smart waste management systems while supporting more environmentally friendly recycling programs and a more sustainable future.*

Corresponding Author: UMLA Nawarathne email:lihiniama@gmail.com

ORCID: 0009-0002-6720-9231

## 1. INTRODUCTION

The increase in global population and consumption has resulted in unprecedented levels of municipal solid waste (MSW), causing enormous environmental, economic, and public health issues (Bećirović, Ibro and Kalač, 2015; Ncube, Ncube and Voyi, 2017). When waste isn’t disposed of properly, it can seriously harm the environment by polluting the air, contaminating soil and water, releasing greenhouse gases, and even spreading dangerous germs (Yang *et al.*, 2018). The growing volume of plastic waste has become a global concern, primarily due to its long lasting presence in ecosystems and negative impacts on biodiversity (Geyer, Jambeck and Law, 2017). As a result, effective waste management, with a strong emphasis on recycling and resource recovery, has become a crucial requirement for promoting sustainable development and moving to a green economy (Acton, 2013; Rajmohan *et al.*, 2019).

Traditional waste sorting methods, which rely heavily on manual labor, are often inefficient, time-consuming, and prone to human error (Trivedi *et al.*, 2023). These limitations frequently lead to the misclassification of recyclable materials, causing valuable resources to end up in landfills or incinerators. As waste streams grow in both volume and complexity, these challenges are becoming more complicated, highlighting the need for advanced, automated solutions that can deliver accurate and timely waste classification (Shahab, Anjum and Umar, 2022).

In recent years, new technologies based on artificial intelligence (AI) and deep learning have opened up promising opportunities to enhance waste management practices (Abdallah *et al.*, 2020; Trivedi *et al.*, 2023). Convolutional Neural Networks (CNNs) have gained significant progress as effective technology for automating the identification and classification of various waste materials through image classification and pattern recognition tasks (Adedeji and Wang, 2019). By learning complex, high level features from visual data, CNNs enable accurate differentiation and categorization of various waste types.

Deep learning and Convolutional Neural Networks (CNNs) have been widely recognized for their effectiveness and adaptability across various sectors, offering substantial advantages in automation, accuracy, and efficiency. In agriculture, deep learning models have demonstrated high accuracy in the early detection of plant diseases, such as identifying blister blight in Sri Lankan tea plants, enabling timely intervention to protect tea crops (Hewawitharana *et al.*, 2023). In the medical field, CNNs have been applied in diagnostic processes, particularly in the precise classification of histopathological images used in breast cancer diagnosis (Spanhol *et al.*, 2016). Additionally, in remote sensing and environmental monitoring, CNN perform well at hyperspectral image classification by combining spectral and spatial properties, resulting in better analysis and understanding of complicated environmental data (Vaddi and Manoharan, 2020). These diverse applications emphasize the transformative potential of deep learning, highlighting its ability to process and interpret visual data, automate labor intensive tasks, and deliver high accuracy insights across critical domains.

You Only Look Once (YOLO) models have emerged as leading deep learning architectures for real time object detection, widely recognized for their balance of high accuracy and fast processing speed (Redmon and Farhadi, 2018; Jiang *et al.*, 2022). They also have the best speed and accuracy for image processing while the detection performance is best suited for applications that require immediate classification, such as automated sorting lines for waste classification. Many CNN architectures such as DenseNet, MobileNet, ResNet, and EfficientNet have all been shown to perform image classification tasks successfully (Sultana, Sufian and Dutta, 2018). However, the application of these various CNN architectures for waste classification, especially compared to the most up to date YOLO models, is an area for further study for practical applications in the real world scenario of waste classification.

This research study is aimed at making the next steps in intelligent waste management systems by evaluating YOLOv8’s performance for automated waste classification. For this purpose, the study will be using a publicly available dataset from Kaggle, which will allow to thoroughly test YOLO models’ abilities to identify and classify different waste items. Additionally, will compare YOLO modes’ performance against established CNN architectures such as DenseNet201, ResNet101V2, InceptionResNetV2, and NASNetLarge to determine the best model for this application. The findings are expected to provide guidance to the development and implementation of automated waste collection facilities that are both efficient and sustainable.

## 2. LITERATURE REVIEW

Artificial intelligence, particularly deep learning, has significantly advanced the field of waste management by shifting away from traditional manual methods to more automated and efficient solutions. Numerous studies have looked into various deep learning architectures for waste classification, with the aim of improving sorting accuracy and efficiency.

Early attempts at automated waste classification primarily relied on traditional machine learning approaches combined with manual feature engineering. The advent of deep learning, particularly Convolutional

Neural Networks (CNNs), has significantly advanced this domain by enabling automatic extraction of hierarchical features directly from raw image data (Malik *et al.*, 2022). Various CNN architectures have been explored for classifying different categories of waste. Notably, models such as ResNet, MobileNet, and EfficientNet have demonstrated strong performance, achieving high accuracy across multiple benchmark datasets (Md Afique Amin, Nasik Sami and Hassan, 2021; Chhabra *et al.*, 2024; Nawarathne and Walgampaya, 2024). Despite these advancements, such architectures often demand substantial computational resources, which can limit their practicality for rea time applications due to model complexity and inference time (Adedeji and Wang, 2019).

Recent research has increasingly focused on object detection models, particularly the You Only Look Once (YOLO) series, due to their favorable balance of speed and accuracy, which makes them well suited for real time waste classification systems. Unlike two stage detectors, YOLO models predict bounding boxes and class probabilities directly from the entire image in a single pass, resulting in significantly faster processing times (Diwan, Anirudh and Tembhurne, 2023). Several YOLO variants, including YOLOv3, YOLOv4, and YOLOv5, have been successfully applied in waste management applications. Studies have demonstrated YOLO’s ability to identify specific waste items on conveyor belts, enabling the development of intelligent recycling robots (Diwan, Anirudh and Tembhurne, 2023; Promboonruang, Boonrod and Ratchatawetchakul, 2024; Yudin *et al.*, 2024). The continuous evolution of the YOLO architecture, which has resulted in versions such as YOLOv8, offers additional improvements in detection accuracy and efficiency, addressing some of the constraints encountered in previous models (Hussain, 2024).

Beyond general waste classification, researchers have focused on specific waste streams and challenging scenarios. Studies have looked at the classification of plastic waste, which is especially important given its environmental impact, and used deep learning models to differentiate between distinct plastic types for effective recycling (Bobulski and Kubanek, 2021; Ramos, Lopes and Mendonça, 2024). Additionally, the integration of deep learning with robotic systems for automated waste collection and sorting has been an important field of research, demonstrating the possibility for fully autonomous waste management solutions (Rutqvist, Kleyko and Blomstedt, 2020). The combination of advanced sensor technologies and AI has also been investigated to improve the robustness of waste detection systems, particularly for complex environments (Popescu *et al.*, 2024; Lakhouit, 2025).

Despite these notable advances, several challenges persist in the field of waste classification. One of the most critical issues is the need for large, diverse, and high quality datasets that accurately represent real world variations in waste materials. Insufficient or imbalanced data can significantly hinder model performance, limiting the generalizability and robustness of AI driven solutions (Fang, Yu, Chen, Osman, Farghali, Ihara, Hamza, Rooney and Yap, 2023; Zhu, Yang and Ren, 2023). The variability in waste item appearance caused by different sizes, shapes, colors, lighting conditions, and levels of contamination also presents a significant challenge for robust classification. Furthermore, the computational needs of deploying complex deep learning models in embedded systems or real time industrial environments necessitate ongoing adjustments.

In the recent years, studies have focused on implementing deep learning based techniques into automated waste classification systems. D. Yudin et al. (2024) developed a hierarchical waste detection pipeline based on weakly supervised segmentation with images originating from recycling plants, emphasizing the relevance of spatial assignment of waste categories without total pixel level supervision (Yudin *et al.*, 2024). On the contrary, U.M.M.P.K Nawarathne and C.Walgampaya (2024) performed a comparative analysis of convolutional neural network (CNN) models applied to the identical dataset, assessing their efficacy in identifying garbage photos based on visual characteristics (Nawarathne and Walgampaya, 2024). Even though both studies used the same dataset as this current study, they have not utilized any versions of the YOLO architecture for waste image classification. The present study seeks to fill this gap by examining the applicability of YOLO models, adapted for image level classification, within the framework of garbage classification.

The literature review reveals a definite trend toward increasingly powerful and efficient deep learning models for waste classification. While CNNs have provided a solid basis, the transition to real time object identification models such as YOLO represents an important step toward practical, deployable automated waste sorting systems. This study will build on this foundation by primarily evaluating the cutting edge YOLOv8 architecture, comparing its performance to established pre-trained CNN models, and demonstrating its efficacy on a large dataset to advance the capabilities of intelligent waste management.

# 3. METHODOLOGY

## 3.1 Dataset

The research utilized the publicly available Kaggle dataset, WARP-C (Waste Recycling Plant) dataset, which comprises a diverse collection of images representing various categories of waste materials commonly found in recycling plants (Fang, Yu, Chen, Osman, Farghali, Ihara, Hamza, Rooney, Yap, *et al.*, 2023). The dataset consists of five folders categorizing classes such as bottles, cans, canisters, cardboard, and detergents. The dataset was further divided into a train set with 8823 images and a test set with 1551 images. Unlike other waste datasets, this collection of objects are distorted and overlaps with other objects and has been taken from poor lighting conditions. Figure 1 shows some sample images of the WARP-C dataset.

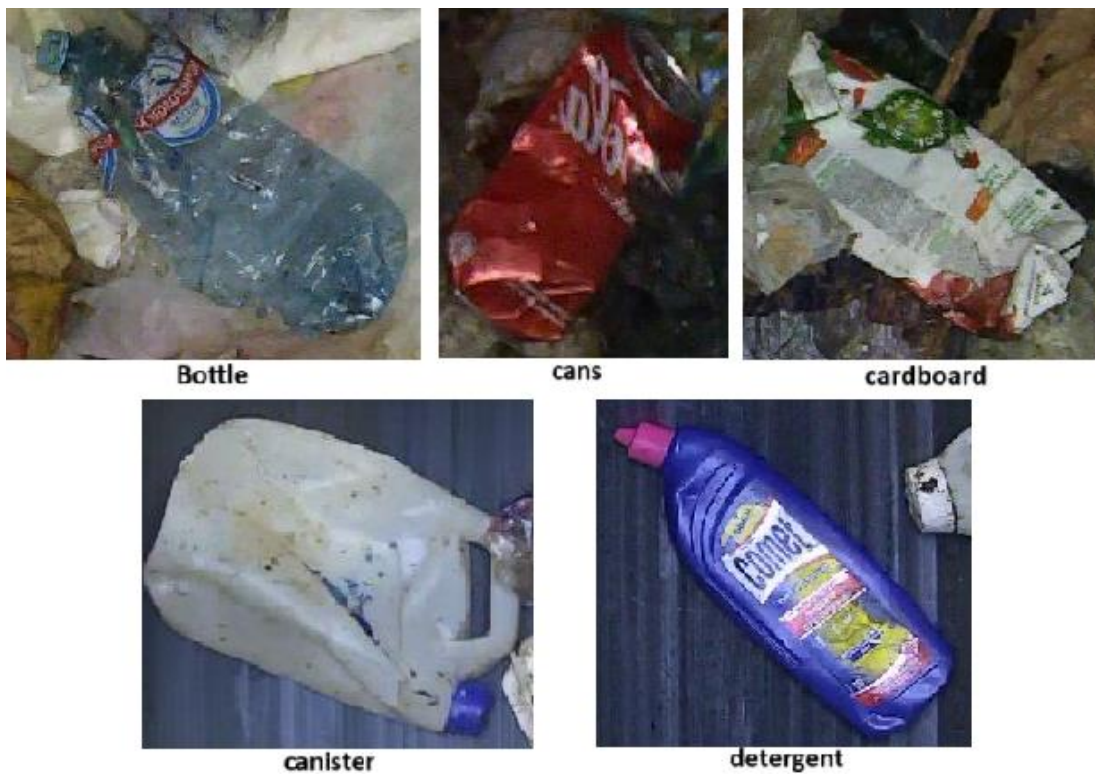

**Figure 1: A sample of the original dataset.**

## 3.2 Preprocess for training

Before applying the dataset to classification models, several pre-processing steps were followed. Because of the noisy behavior of the collected data, applying effective data pre-processing was crucial for optimizing model performance and ensuring robust generalization. This study’s workflow involved several key steps, starting where all images being uniformly resized to a dimension of $256 \times 256$ pixels to ensure consistent input dimensions for all models, facilitating efficient batch processing and feature extraction.

To investigate the impact of color information on classification accuracy, all images in the dataset were subsequently converted to grayscale before model training. The objective behind this rationale was to allow models to learn features based on shapes, textures, and edges, potentially reducing reliance on color cues that can differ based on lighting circumstances or waste groups. In addition, to improve model robustness and prevent overfitting, extensive data augmentation techniques were used during training for both the YOLO models and the comparative CNN models. For YOLO, augmentations included various combinations of changing image properties such as hue, saturation, value, rotation, translation, scaling, shearing, vertical and horizontal flipping, mosaic, mixup, cutmix, erasing, and copy-paste in the training command. For the comparative CNN models, TensorFlow’s ImageDataGenerator was employed, applying transformations such as rescaling, rotation, width and height shifts, shearing, zooming, and horizontal flipping to training images, while test images were only rescaled.

## 3.3 Model Training

This study mainly focuses on classifying the waste collection into five distinct classes. Therefore, transfer learning pre trained models and YOLO models are utilized to carry out this task.

### 1. YOLO Training

The YOLO classification models were trained via the Ultralytics framework. Numerous combinations of number of epochs, image size, worker count, initial learning rate, and batch size were experimented to obtain peak performance. The training method took advantage of the considerable data augmentation approaches described in the previous section.

The You Only Look Once (YOLO) family of models has consistently performed exceptionally in a variety of computer vision tasks, particularly real-time object detection and classification. Because of their high efficiency, YOLO models are ideal for applications requiring rapid inference, such as autonomous driving, surveillance, and industrial automation. In classification challenges, YOLO’s extensive feature extraction capabilities, inherited from its backbone architectures, let it to effectively learn discriminative features for categorizing objects in complex and varied contexts. In this study, YOLOv8 and YOLOv11 has utilized.

### 2. Comparative Analysis

Pre-trained models are a significant paradigm in deep learning in which a model is first trained on a large dataset for a generic objective (ex: image recognition on ImageNet) and then customized for a specific, often smaller, dataset. This approach takes advantage of the knowledge gained from extensive initial training, allowing the model to extract highly relevant features from images that can then be fine-tuned for the target task. This drastically eliminates the requirement for significant task-specific datasets and accelerates the training process, frequently resulting in better performance than building a model from scratch. Keras, a high level API for developing and training deep learning models, offers convenient access to a variety of pre trained CNN architectures, including DenseNet, MobileNet, ResNet, and EfficientNet. These models include weights learnt from millions of photos and hundreds of object categories, providing a strong foundation for a wide range of computer vision applications.

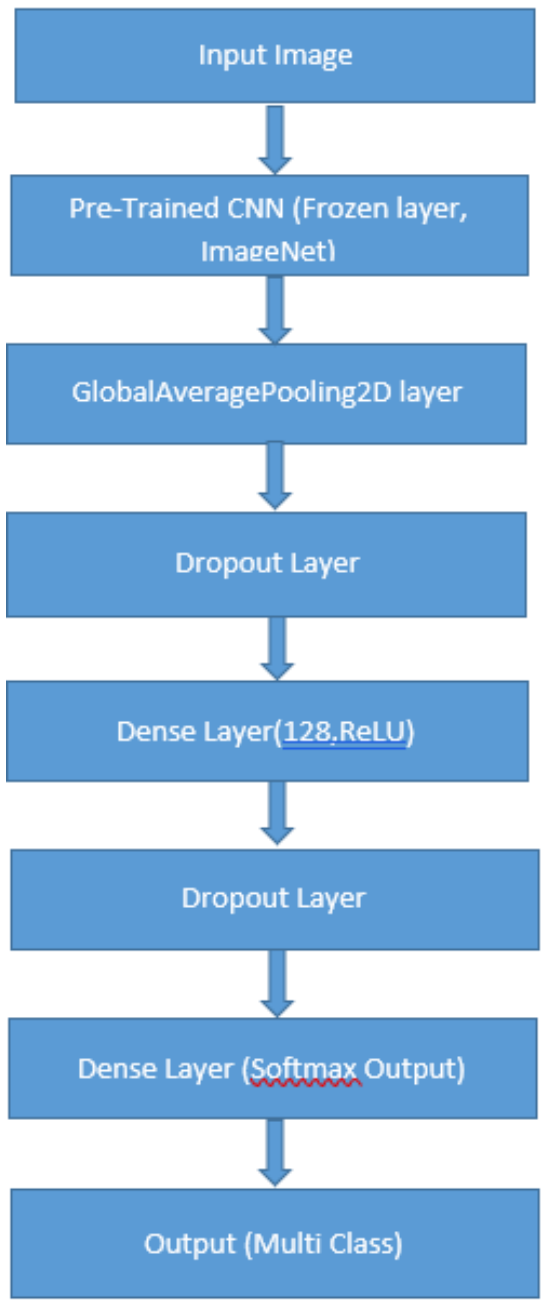

**Figure 2: Transfer Learning Model Architecture.**

Several well-known CNN models, including DenseNet201, DenseNet201, EfficientNetV2B0, InceptionResNetV2, NASNetLarge, and NASNetMobile were trained using TensorFlow and Keras for this studey. These models used a transfer learning approach, with weights pre trained on the ImageNet dataset, base layers frozen, and a custom classification head was added. This head included a GlobalAveragePooling2D layer, a Dropout layer with a value of 0.5, a single Dense layer with 128 neurons and ReLU activation, and another Dropout layer with a value of 0.3. This head culminated in a final Dense layer with softmax activation for multi-class outputs. All CNN models were built using the Adam optimizer with a fixed learning rate, categorical_crossentropy loss, and accuracy as the key metric. The model was trained for 50 with an adjusted batch size. The applied steps of the CNN architecture are demonstrated on the Figure 2.

## 4. RESULTS AND DISCUSSION

The experimental results were derived from the curated Kaggle dataset, where comparative CNN models utilized pre-existing training and testing splits, and the YOLO models’ training data were further segmented into a (0.8,0.2) train/validation split using the split folders library while retaining the original test set for final validation. The main metric for evaluation was classification accuracy on the test data set, accompanied by confusion matrix, micro average precision and recall, and training accuracy and validation accuracy trends. Each model has been trained with 50 epochs.

Among the set of comparative Convolutional Neural Network (CNN) architectures, the models’ accuracy ranges from 83% to 87%. These findings highlight the robust feature extraction capabilities of pre-trained CNNs when applied to specific classification tasks via transfer learning. The adoption of data augmentation approaches across all models improved their robustness and capacity to generalize to new data, reducing overfitting. The constant convergence of training and validation accuracy, as well as the stability of the loss curves, demonstrated that these models were learning effectively. Table 1 demonstrates the archived accuracies, Macro average precision, and recall values. Based on the table’s metrics data, ResNet152V2 appears to perform well among other CNN architectures with 87% accuracy.

**Table 2: Performance Metrics of Pre-trained Models**

| Model | Accuracy | Macro Average Precision | Macro Average Recall |
| --- | --- | --- | --- |
| NASNetMobile | 0.83 | 0.73 | 0.62 |
| NASNetLarge | 0.83 | 0.75 | 0.64 |
| DenseNet201 | 0.84 | 0.77 | 0.67 |
| InceptionResNetV2 | 0.85 | 0.78 | 0.64 |
| ResNet101V2 | 0.86 | 0.78 | 0.73 |
| ResNet152V2 | 0.87 | 0.81 | 0.74 |
| YOLO11 | 0.89 | 0.79 | 0.79 |
| YOLOv8 | 0.90 | 0.84 | 0.80 |

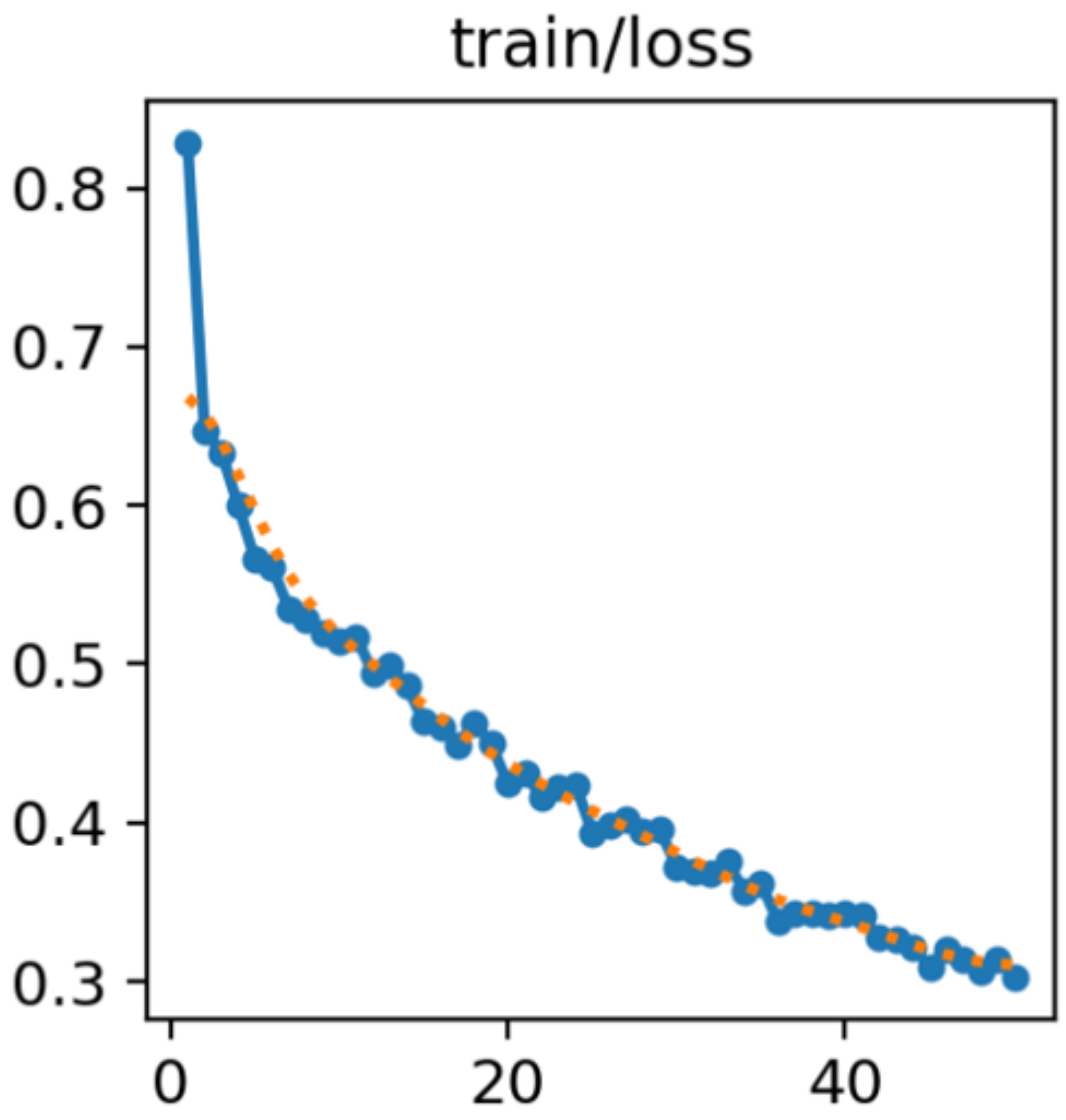

**Figure 3: Training loss curve of the YOLOv8 model**

While two versions of YOLO models were trained, the YOLOv8 classification model outperformed all other architectures tested, with an impressive overall accuracy of 90% along with training and validation loss curves that demonstrated effective convergence. Figure 3, Figure 4, and Figure 5 depict the derived training, validation loss curves, and confusion matrix of the YOLOv8 model. This increased performance is due to numerous characteristics inherent in the YOLO architecture. YOLO models are well known for their single-pass detection capabilities, which enable incredibly quick inference while maintaining high accuracy. Although the YOLOv11 model had an 89% accuracy, the confusion matrix is a slightly distorted distribution among the waste labels compared to the YOLOv8 confusion matrix. Figure 5 depicts the confusion matrix of YOLO11.

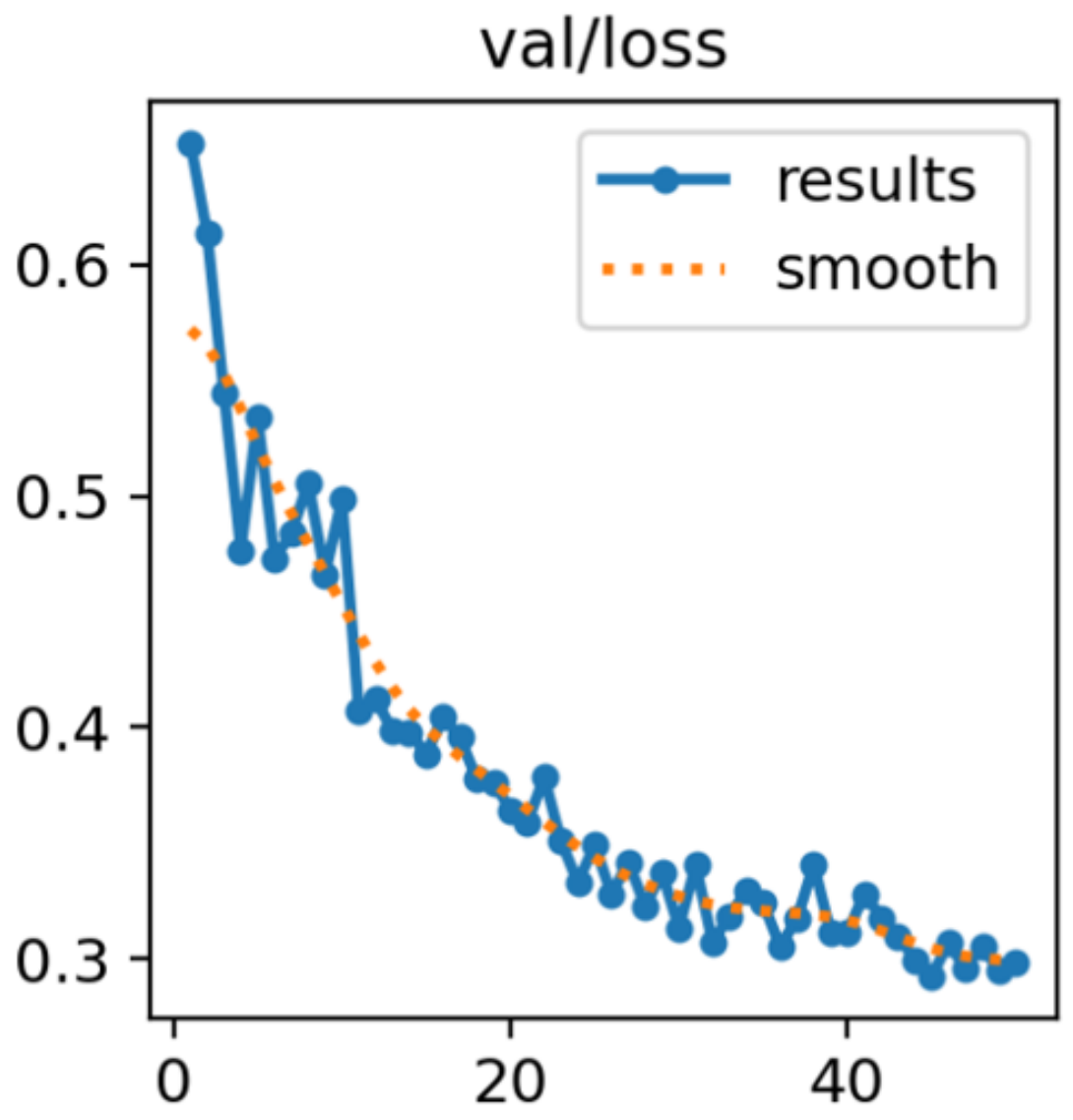

**Figure 4: Validation loss curve of YOLOv8 model**

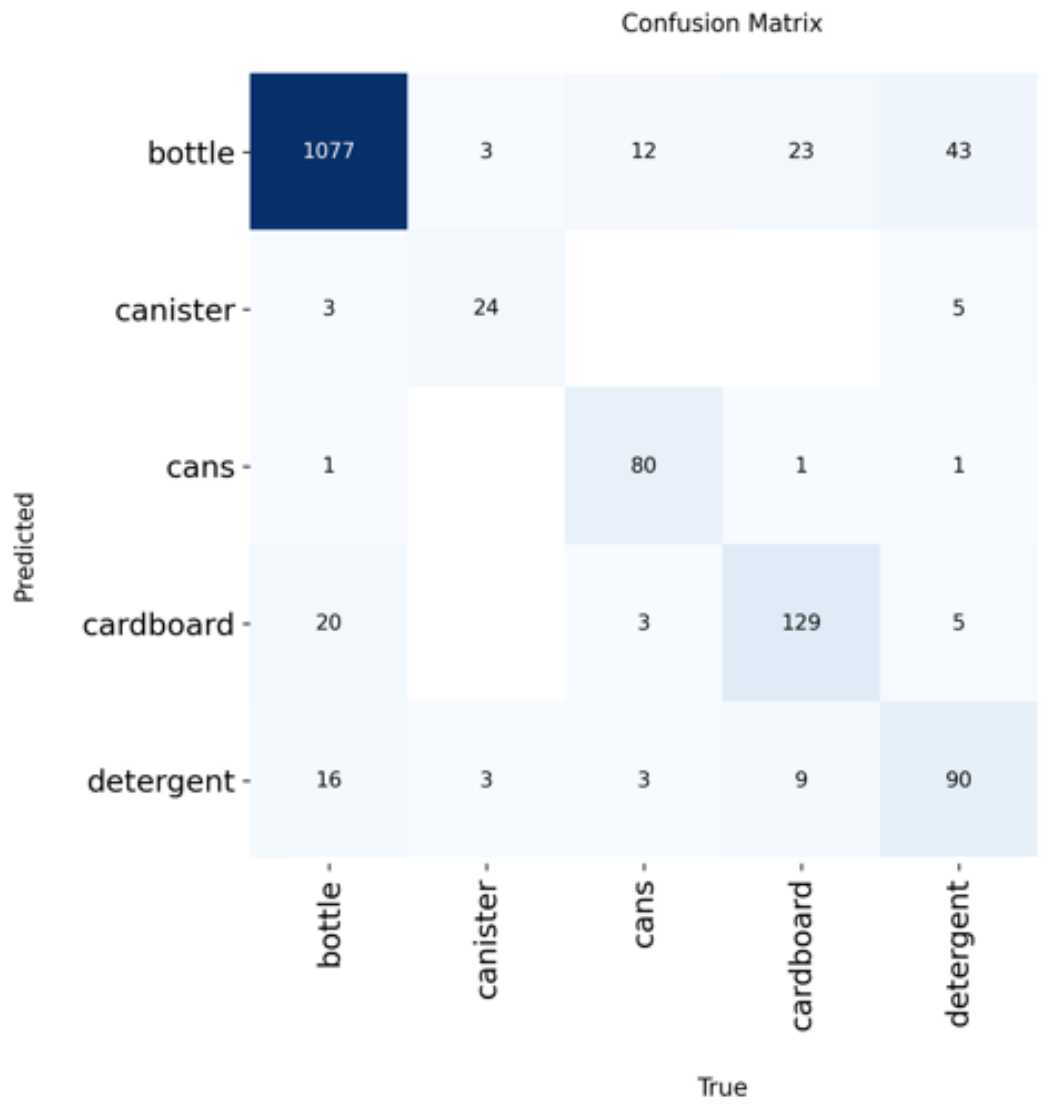

**Figure 5: Confusion matrix of the YOLOv8 model**

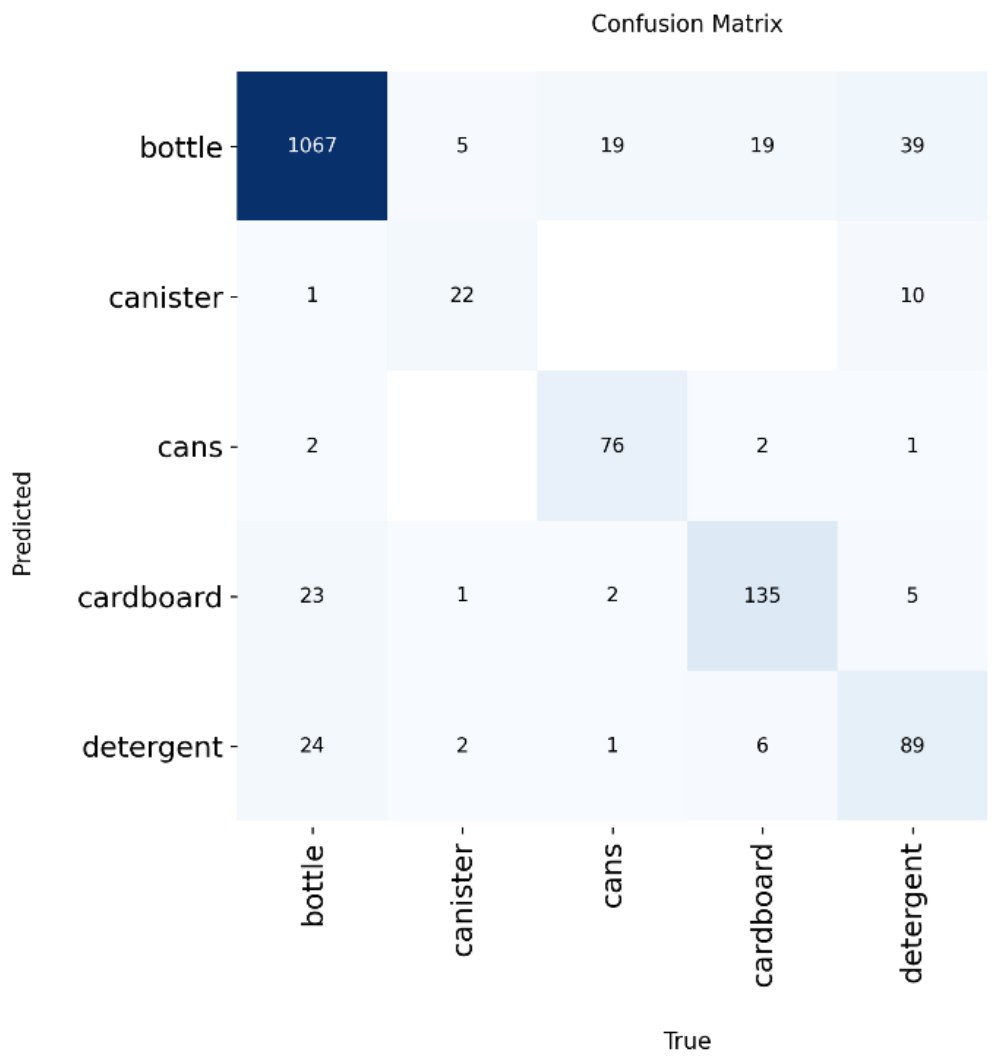

**Figure 6: Confusion matrix of the YOLO11 model**

The decision to convert all images to grayscale during the data pre-processing phase improved the models’ ability to focus on structural and textural features instead of color, which can be inconsistent due to lighting variations, dirt, or material degradation. This method may have contributed to the overall high accuracies reported, especially for YOLOv8, by simplifying the feature space and decreasing potential noise from irrelevant color information. The findings indicate that grayscale processing can be an effective technique for waste sorting, where material composition and shape are frequently more important than exact color tones.

## 5. CONCLUSION

This study effectively addressed the critical need for efficient and accurate automated waste classification systems, which are necessary for combating the global waste crisis and promoting sustainable recycling practices. This research thoroughly evaluated the performance of YOLO models for waste classification using the comprehensive WARP dataset, as well as a comparative analysis with several prominent Convolutional Neural Network (CNN) architectures such as DenseNet201, DenseNet201, EfficientNetV2B0, InceptionResNetV2, NASNetLarge, and NASNetMobile. Through systematic training and evaluation, the experimental results clearly demonstrated the superior efficacy of the YOLOv8 classification model, achieving an impressive 90% accuracy and significantly outperforming all other tested architectures, with ResNet152V2 emerging as the best among comparative CNNs (87%). These findings demonstrate YOLOv8’s exceptional ability to accurately categorize various waste materials, which is critical for real time applications in automated waste sorting facilities.

This study makes a substantial contribution to the development of smart waste management systems which will advance more sustainable resource recovery and a greener future, with potential areas for improved future work including integration with robotic sorting arms, performance with larger datasets, and performance under a range of environmental conditions.